\documentclass[10pt,twocolumn,letterpaper]{article}

\usepackage[pagenumbers]{cvpr} 

\usepackage{cuted} 

\usepackage{currfile} 

\usepackage{caption} 

\usepackage{graphicx} 
\usepackage{amssymb}
\usepackage{amsfonts}
\usepackage{dsfont}
\usepackage{comment}
\usepackage[most]{tcolorbox}

\newcommand{\ours}{LongShot}

\newcommand{\dataset}{NicoPRISM}

\newcommand{\bench}{\dataset{}-VQA}

\newif\ifFtwo
\Ftwotrue
\newcommand{\Fgr}{\ifFtwo F3\else F2\fi}     
\newcommand{\nfail}{\ifFtwo three\else two\fi}

\newif\ifStudy
\Studytrue

\newcommand{\mAcc}{Acc}                          
\newcommand{\mGAcc}{G-Acc}                       
\newcommand{\mEvR}{EvR}                          
\newcommand{\mSetR}{SetR}                        
\newcommand{\mSetP}{SetP}                        
\newcommand{\mIntr}{Intr}                        
\newcommand{\mIntrH}{Intr$_{\mathrm{H}}$}        
\newcommand{\mIntrT}{Intr$_{\mathrm{T}}$}        
\newcommand{\mEvU}{EvU} 
\newcommand{\mGSetR}{\mbox{G-SetR}}                    

\newcommand{\TODO}[1]{\textbf{\color{red}[TODO]}}

\usepackage{pifont}
\usepackage[dvipsnames]{xcolor}
\newcommand{\cmark}{\textcolor{OliveGreen}{\ding{51}}}
\newcommand{\xmark}{\textcolor{red}{\ding{55}}}

\renewcommand{\paragraph}[1]{\vspace{.5em}\noindent\textbf{#1}}

\newcommand{\recthumb}[3]{\parbox[t]{1.68cm}{\centering{\setlength{\fboxsep}{0.8pt}\setlength{\fboxrule}{1.3pt}%
  \fcolorbox{#2}{white}{\parbox[c][1.40cm][c]{1.40cm}{\centering\IfFileExists{#1}%
  {\includegraphics[width=1.40cm,height=1.40cm,keepaspectratio]{#1}}{}}}}\\[0.5pt]{\fontsize{5.5}{6}\selectfont #3}}}
\colorlet{okframe}{green!55!black}
\colorlet{noframe}{gray!45}

\usepackage{amsmath,amssymb}
\usepackage{booktabs}
\usepackage{graphicx}
\usepackage{xcolor}
\usepackage{enumitem}
\usepackage{multirow}
\usepackage{pifont}

\usepackage{dblfloatfix}
\usepackage{placeins}                    

\providecommand{\ie}{\textit{i.e.}}
\providecommand{\eg}{\textit{e.g.}}

\definecolor{cvprblue}{rgb}{0.21,0.49,0.74}
\usepackage[pagebackref,breaklinks,colorlinks,allcolors=cvprblue]{hyperref}

\def\confName{CVPR}
\def\confYear{2027}

\title{\ours{}: Query-Aware Embedding Spaces for Long-Tailed Image Search in Multimodal Retrieval-Augmented Generation}

\author{
  Manuel Serna-Aguilera$^{1, 3}$, 
  Thanh-Dat Truong$^{1, 3}$, 
  Mercy Irungu$^{2}$, 
  Hudson Neal Trice$^{1, 3}$, \\
  Page Dobbs$^{2}$, 
  Khoa Luu$^{1, 3}$ \\
  $^{1}$Department of Electrical Engineering and Computer Science, University of Arkansas, AR \\
  $^{2}$Fay W. Boozman College of Public Health, University of Arkansas for Medical Sciences, AR \\
  $^{3}$CVIU Lab, University of Arkansas, AR \\
  \small{\texttt{\{mserna, tt032, htrice, khoaluu\}@uark.edu}} \quad
  \small{\texttt{\{mirungu, PDDobbs\}@uams.edu}}
}

\begin{document}
\maketitle

\begin{abstract}

With the rapid innovation of tobacco and nicotine products, public health surveillance must identify sparsely represented products in long-tailed collections of images, product records, and documents, and retrieve corresponding evidence. In this work, we address weak-key scenarios, where the query image identifies the product but carries little information about the answer, which resides in other index records, \eg, nicotine strength. Retrieval-augmented generation (RAG) fits this setting, yet off-the-shelf multimodal retrieval ranks evidence by counts, \ie, of images, records, and graph incidences, rather than by what the question asks. First, products with more images win in identification and fill the context, and image similarity selects a product’s records irrespective of the requested attribute. Second, cross-product matching trades fairness for precision, under-returning tail products, \ie, those with few images. Lastly, hypergraph expansion ranks facts by entity degree, favoring generic entities over the product’s own. Thus, we propose \textbf{LongShot}, which keeps the encoders and generator off-the-shelf and learns embedding spaces only where off-the-shelf similarity cannot express what a weak-key question asks. LongShot allocates context per product, ranks a product’s records by the question, aligns attribute embeddings across products using product-balanced value sets and size-neutral pooling, and replaces degree with a learned fact key in hypergraph expansion, training lightweight heads on the indexed corpus alone. We also introduce \textbf{NicoPRISM}
\footnote{\url{https://uark-cviu.github.io/projects/smart-health/}},
a collection of 161,563 images of 292 products and 720 documents, with a benchmark of weak-key questions. On its test split, LongShot grounds more answers than any baseline, both within the pictured product and across products.
\vspace{-2mm}
\end{abstract}    
\section{Introduction}
\label{sec:introduction}

\begin{figure}[!t]
\centering
\includegraphics[width=0.9\columnwidth]{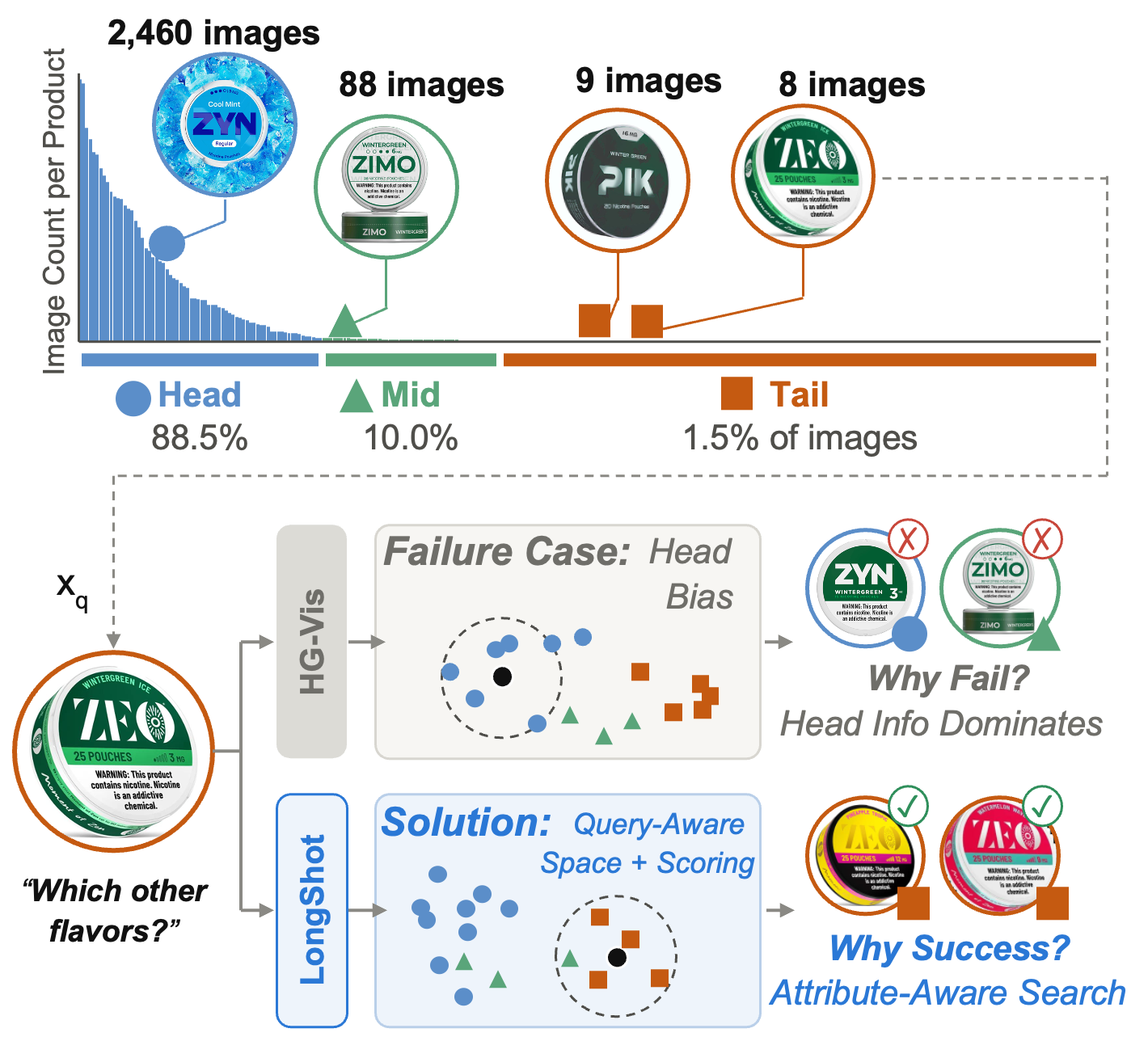}
\vspace{-2mm}
\caption{
    Weak-key VQA with \ours{}. The query image identifies a sparsely represented product, but not the requested answer. The best off-the-shelf baseline (HG-Vis) retrieves records similar to the query image, whereas \textbf{\ours{}} retrieves records that answer the question. 
    \textbf{Best viewed in color and with zoom.}
}
\label{fig:page1_fig}
\vspace{-5mm}
\end{figure}

Rapid innovation in tobacco and nicotine products has created a long-tailed visual landscape. Surveillance must identify sparsely represented products in large knowledge bases and then retrieve specific evidence to answer public health questions. Most such questions are \textit{weak-key}, \ie, the query image identifies the product but carries little signal about the answer, stated in the product's other records, \eg, its nicotine strength, or in other products that share an attribute. Such queries require retrieval-augmented generation (RAG), whose success depends critically on how the evidence is \textit{embedded} and ranked.

Current multimodal RAG retrieves with off-the-shelf image and text embeddings, and graph-based variants expand the context through structural signals such as entity degree. These choices \textbf{\textit{produce \nfail{} failure cases in long-tailed retrieval}}.
\textit{First}, evidence selection is \textbf{blind to the query}. Already at identification, nearest-image retrieval favors the head, since products with more images receive more chances at a high similarity score 
(85\% of misidentified Tail query images are matched to a Head product, compared to 17\% when each product keeps one image) 
and within the identified product, image similarity is \textbf{attribute-blind} (Fig.~\ref{fig:page1_fig}), favoring near-duplicates of the query regardless of the attribute asked. 
\ifFtwo
\textit{Second}, matching attributes across products incurs a \textbf{precision--fairness tradeoff}, as the most precise scorers return Tail products at under half their expected share among the products with the matched attribute (\eg, a Tail product with ``mint flavor'' is found less than half as often as the average product with mint flavor). 
\fi
\textit{\ifFtwo Lastly\else Second\fi}, \textbf{degree-ranked expansion} favors the hub entities, \eg, generic language, over the product's own facts even when those facts are in the graph.
Thus, long-tail RAG in weak key settings is limited by the \textbf{underlying embedding geometry} and scoring, not only by what is indexed.

In this embedding problem, we keep encoders and generators fixed (off-the-shelf) and learn embeddings only where off-the-shelf similarity fails. 
Then, we propose a new \textbf{Long}-tail products with few \textbf{Shot}s \textbf{(\ours{})} learning approach to address these limitations. 
\textit{First}, records within the identified product are ranked by the \textbf{question}, not the image.
\ifFtwo
\textit{Second}, a \textbf{pattern objective} aligns attribute-specific embeddings with value sets built from one record per product, and other products pool their records via a log-mean-exp that normalizes by record count, so matches are found regardless of product size.
\fi
\textit{\ifFtwo Lastly\else Second\fi}, a \textbf{fact objective} learns a ``fact key'' that replaces node degree in hypergraph expansion, trained on the facts HyperGraphRAG~\cite{luo2025hypergraphragretrievalaugmentedgenerationhypergraphstructured} reaches from a product's entities.
Together, these components decide \textbf{which product} a query depicts, \textbf{which evidence} answers it, and \textbf{which facts} the graph contributes.
%
We study this problem on our new developed \textbf{Nico}tine \textbf{PR}oduct \textbf{I}mages for \textbf{S}urveillance and \textbf{M}ultimodal RAG \textbf{(\dataset{})} dataset. It includes 161,563 tobacco and nicotine images of 292 identified products (and unidentified products kept as distractors), along with product, vendor, and policy documents; its weak-key visual question answering (VQA) benchmark of own- and cross-product questions separates product recognition from evidence retrieval.

\noindent
\textbf{Contributions of this Work.}
This work presents \ours{}, a retrieval method for long-tailed weak-key multimodal RAG, and \dataset{}, a dataset and benchmark for this setting, with \textit{four contributions}. 
First, we show that off-the-shelf retrieval ranks evidence by how many images, records, or graph links a product has rather than by what the question asks, and identify three failure cases of long-tailed multimodal RAG. 
Second, we propose \ours{}, which addresses each observed failure case, learning query-aware embedding spaces only where off-the-shelf similarity fails.
Third, we present the \dataset{} dataset, including 161,563 images of 292 products and 720 documents, with a benchmark of weak-key own- and cross-product questions. 
Lastly, \ours{} achieves state-of-the-art (SOTA) \textit{grounded accuracy} with both generators 
and grounds the most evidence on cross-product answers. 
The consistent and outstanding performance of our method shows that \textit{long-tailed weak-key RAG is limited by which evidence is retrieved rather than by how a generator uses it}.

\section{Related Work} \label{sec:related-work}

\begin{figure*}[!t]
\centering
\includegraphics[width=0.85\linewidth]{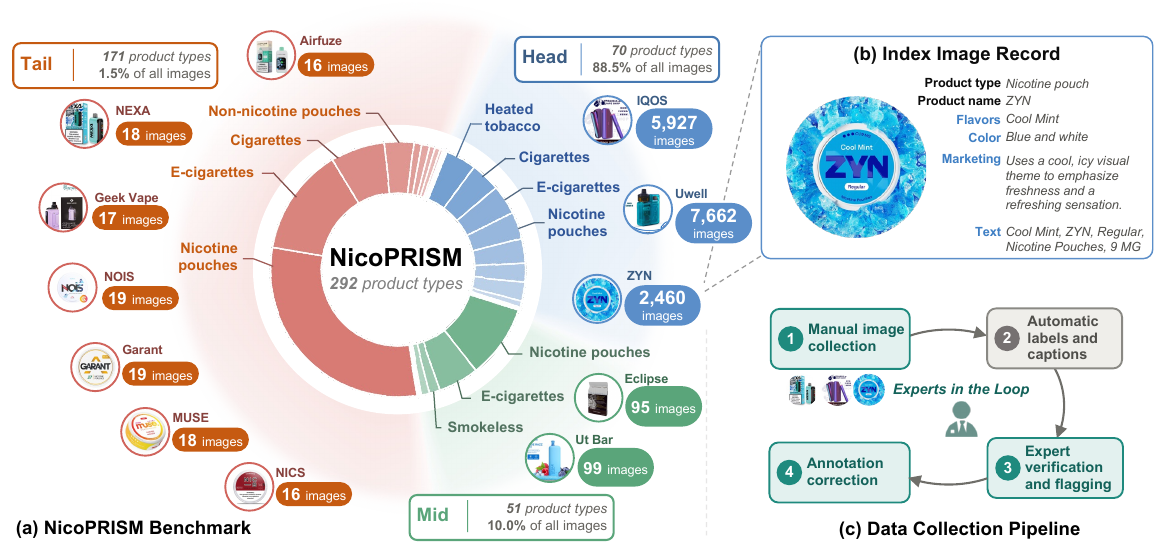}
\caption{
    An overview of \textbf{\dataset{}}. 
    \textbf{(a)} 292 products by tier and product type (arc length $\propto$ products), where 70 Head products hold 88.5\% of images and 171 Tail products hold 1.5\%. 
    \textbf{(b)} An indexed image record with its labels and caption fields. 
    \textbf{(c)} Data collection with experts in the loop. 
    \textbf{Best viewed in color and with zoom}. 
}
\label{fig:dataset}
\end{figure*}

\subsection{Learnable Embeddings for Long-Tailedness}
\label{subsec:related-embeddings}

Conditional Similarity Networks~\cite{veit2017conditional} learn subspaces for different similarity conditions, later work learns attribute- and class-specific representations for fine-grained retrieval~\cite{jiao2023attributeclass}, and Search-Adaptor~\cite{yoon2024searchadaptor} adapts pretrained embeddings with query--corpus supervision rather than retraining the encoder. Under class imbalance, supervised contrastive learning favors frequent classes~\cite{cui2021parametric}, which BCL~\cite{zhu2022balanced} and Targeted SupCon~\cite{li2022targeted} counter by rebalancing the embedding geometry. 
Fair RAG ~\cite{kim2025fairrag} gives equally relevant documents equal expected exposure by sampling rankings stochastically, instead of studying embeddings. 
In our case, however, we operate in a multimodal space (image, captions, documents) where products share attribute values; we study how product size biases multimodal retrieval toward Head products, and learn embeddings that make cross-product matching fair while maintaining performance close to the most precise off-the-shelf scorer.

\subsection{Retrieval-Augmented Generation}
\label{subsec:related-rag}

RAG augments generation with evidence retrieved from an external index or ``knowledge''. MuRAG~\cite{chen2022muragmultimodalretrievalaugmentedgenerator} extends this formulation to images and text through a learned multimodal retrieval space. Structured RAG instead represents relations among evidence. HippoRAG~2~\cite{gutiérrez2025ragmemorynonparametriccontinual} uses graph-based propagation, LightRAG~\cite{guo2025lightragsimplefastretrievalaugmented} combines graph structure with low- and high-level retrieval, and HyperGraphRAG~\cite{luo2025hypergraphragretrievalaugmentedgenerationhypergraphstructured} preserves $n$-ary relations through hyperedges. RAG-Anything~\cite{guo2025raganythingallinoneragframework} further extends structured retrieval~\cite{guo2025lightragsimplefastretrievalaugmented} to multimodal content. These methods mainly change how evidence is indexed, connected, or expanded, often ranking it by connectivity, which is prone to hubness~\cite{radovanovic2010hubs}. 
We instead study the representations these systems consume under long-tailed data and learn attribute-aware similarities that also rank hypergraph expansion.

\subsection{Tobacco and Nicotine Surveillance}
\label{subsec:related-datasets}

Machine learning is increasingly used for large-scale tobacco and nicotine surveillance, particularly over visual social media. Recent work detects e-cigarette products in Instagram and TikTok imagery~\cite{vassey2024scalable-tobacco,murthy-tobacco-dataset-2024}, analyzes tobacco-related videos and marketing content~\cite{chappa2024phad,chappa2024advanced,kong2023understanding}, and uses multimodal representations to characterize vaping-related imagery~\cite{xie2024antivaping}. Natural language methods have similarly been used to identify promotion and sales of emerging synthetic nicotine products~\cite{shah2024syntheticnicotine}, while recent work applies large language and vision-language models to automated tobacco surveillance~\cite{twitter-tobacco-llm-2025, vassey2026generativeai}. 
These approaches primarily detect, classify, or analyze content in the observed post without referencing an external knowledge base.

\section{The Proposed \dataset{} Benchmark}
\label{sec:dataset}

\begin{figure*}[!t]
\centering
\includegraphics[width=0.9\linewidth]{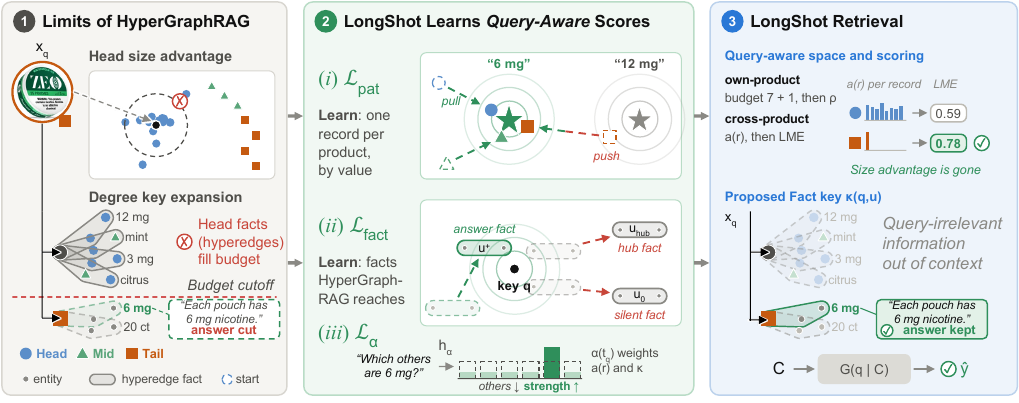}
\caption{
    The \ours{} framework for long-tail embedding learning for multimodal retrieval-augmented generation. 
    Query-aware retrieval improves grounded response in Generator $G$'s output $\hat{y}$ given a query $q=(\mathbf{x}_q,t_q)$ and context $C$. 
    \textbf{Best viewed in color and with zoom.} 
}
\label{fig:method}
\end{figure*}

\paragraph{Dataset release and scope.}
\dataset{} contains 161,563 tobacco and nicotine images, 154,735 from web catalogs and 6,828 video frames from TikTok and YouTube, labeled with 292 identified products; images whose product could not be identified are labeled ``unknown''. It also contains 720 documents covering products, health information, and legislation. 
Annotations (labels and captions) were vetted and verified by our team (Fig.~\ref{fig:dataset}). 
Experiments use the web-catalog images, of which 937 are held out as query images; the remaining 153,798 records form the index, namely 144,925 labeled records over 256 products and 11 product types, and 8,873 ``unknown'' records kept as distractors. 
In our work, a ``product'' denotes a brand (or group). 
\dataset{} is released for non-commercial research under \texttt{\textbf{CC~BY-NC~4.0}}. We do not redistribute images directly, but release metadata, labels, captions, embeddings, \etc

\paragraph{Data collection.}
We collect web-catalog images and social media video frames by searching product names via Apify~\cite{apify-citation}, sampling video frames at fixed rates. 
Near-duplicates are removed, and our team of public health researchers manually removed irrelevant and mislabeled images. 
Each web-catalog image includes attribute captions relevant to public health, such as marketing claims and imagery, flavor messaging, and packaging text; the documents include vendor pages and articles about the labeled products, along with public health and legislative materials. Existing VQA benchmarks ask about what the image shows, whereas surveillance asks about what it does not; we therefore construct a benchmark in which the product image is only a \textit{weak key} to evidence stored elsewhere. Full collection details are in the supplementary.

\paragraph{The index.}
Formally, let $\mathcal{R}=\{r_i=(\mathbf{x}_i,\mathcal{Y}_i,\mathcal{A}_i)\}_{i=1}^{N}$ denote records in the index $\mathcal{K}$, where $\mathbf{x}_i$ is an image, $\mathcal{Y}_i=(y_i^{(pn)},y_i^{(pt)})$ are product-name and type labels, and $\mathcal{A}_i$ contains its attribute captions (up to seven attribute types; supplementary). We define a record's product or group as $g(r_i)=y_i^{(pn)}$ and denote the set of products as $\mathcal{G}$. The document collection $\mathcal{D}$ contains brand/vendor, product-type, and policy material, chunked into passages $\mathcal{P}$; $\mathcal{K}$ contains 3,721 chunks, with brand pages for 229 products.
Further index details are in the supplementary.

\paragraph{Long-tail split.}
For product $g$, let $\mathcal{R}_g=\{r:g(r)=g\}$ and $L_g=|\mathcal{R}_g|$. Products are grouped into Head ($L_g>100$), Mid ($20\leq L_g\leq100$), and Tail ($L_g<20$) tiers. Of the 270 web-catalog products, 70 are Head, 51 Mid, and 149 Tail; 14 of the Tail products keep no record in $\mathcal{K}$, since all their images are query images. 
With the 23 products seen only in TikTok frames, all 292 products split into 70 Head, 51 Mid, and 171 Tail products. 
Let us denote a query as $q=(\mathbf{x}_q,t_q)$, where $\mathbf{x}_q$ is the query image and $t_q$ is the question text (as a string). $\mathcal{K}$ excludes query images.

\paragraph{Weak-key VQA benchmark.}
We treat all questions as one benchmark, \bench{}, with two kinds of questions about Mid and Tail products, both \textit{weak-key}, \ie, the image identifies the product while the answer is stated elsewhere. \textit{Own-product} questions ask about the pictured product, and the answer is stated in its other records; these include hidden-attribute recall, multi-value recall, two-hop identification, flavor--strength binding, and visually similar Head ``look-alikes'' that cause confusion in retrieval and expansion (head-choose, see Fig.~\ref{fig:page1_fig}). \textit{Cross-product} questions ask which other products share an attribute value with the pictured product, such as flavor, nicotine strength, claim, imagery, public health concept, or brand line, such that the answers span products (groups). 
\bench{} contains 1,421 questions (1,144 own-product and 277 cross-product). Design decisions use a product-disjoint development split holding about a quarter of the questions within each tier (291 own-product and 73 cross-product), and all results are reported on the remaining test split (853 and 204). Questions were verified by our team of public health researchers. Complete VQA details are in the supplementary material.

\section{Our Proposed Approach}
\label{sec:method}

\paragraph{Preliminaries.}
We use the records $\mathcal{R}$, products $\mathcal{G}$, documents $\mathcal{D}$, passages $\mathcal{P}$, and queries $q=(\mathbf{x}_q,t_q)$ of Sec.~\ref{sec:dataset}, and let $g^\star$ denote the pictured product. We write $f$ for an attribute type and $(f,v)$ for an attribute--value pair, \eg, $(\texttt{flavor},\texttt{mint})$. For an own-product question, $\mathcal{R}_q^\star\subset\mathcal{R}_{g^\star}$ denotes the records that support the answer. Retrieval fills a context $\mathcal{C}_q=\mathcal{C}_r\cup\mathcal{C}_t$, with $k$ product records $\mathcal{C}_r$ (images and their captions) and text $\mathcal{C}_t$ (passages and graph facts), by ranking candidate evidence with a score. 
Following HyperGraphRAG~\cite{luo2025hypergraphragretrievalaugmentedgenerationhypergraphstructured}, a hypergraph index stores $n$-ary relational \textit{facts}, \ie, each fact $u\in\mathcal{E}$ is a statement extracted from a caption or passage and forms a hyperedge $u$ joining every entity $\nu$ it mentions (\eg, a caption stating that a product comes in mango flavor at 5\% nicotine joins the product, ``mango'', and ``5\%''). A fact is \textit{about} product $g$ when it was extracted from $g$'s records (images) or pages (documents).

\vspace{1mm}
\paragraph{Multimodal hypergraph retrieval.} 
\label{subsec:hg-ladder}
\textit{HG-Doc} is HyperGraphRAG~\cite{luo2025hypergraphragretrievalaugmentedgenerationhypergraphstructured} over $\mathcal{D}$ and $\mathcal{P}$. \textit{HG-Cap} verbalizes up to $m$ images per product into the same $n$-ary extraction, following RAG-Anything~\cite{guo2025raganythingallinoneragframework}, which caps evidence recall, since a record of $g^\star$ can reach the context only if it is among the $m$ images verbalized for $g^\star$. \textit{HG-Vis} removes this ceiling with a visual channel over all indexed images on the fixed HG-Cap graph, whose hits map to their records and to the identified products' entities, which seed the expansion, and its graph query adds $t_{\mathrm{d}}$, a description of the query image written by the generator (\eg, the text printed on the pack). With off-the-shelf encoders, HG-Vis still inherits \textbf{F1}--\textbf{\Fgr}, including the size advantage at identification, and serves as the base of \ours{}.

\subsection{Failure Cases of Off-the-Shelf Retrieval}
\label{subsec:method-failures}

We begin by isolating \nfail{} failure cases of off-the-shelf scoring. Further details are in the supplementary. 

\vspace{1mm}
\paragraph{F1: Evidence selection blind to the query.}
Under a weak key, the image decides which product's records enter $\mathcal{C}_r$, but carries little information about the answer. 
First, typical nearest-image retrieval scores product $g$ by its best record, $S_g=\max_{r\in\mathcal{R}_g}\langle\mathbf{x}_q,\mathbf{x}_r\rangle$, and a product with more records receives more chances at this extreme match case. 
We model the score of each record of $g$ as a term shared by all records of $g$, plus an independent term of the record, with mean $\mu_g$, standard deviation $\sigma_g$, and a shared fraction $0 \leq \bar\rho_g < 1$ of the variance. The shared term never changes which record is the best, and for Gaussian terms, \ie, the equicorrelated normal model, the expected best score is the expected maximum of independent draws scaled by $\sqrt{1-\bar\rho_g}$~\cite{owen1962equicorrelated}, giving Eqn.~\eqref{eq:size-advantage}, where $m_L$, the expected maximum of $L$ standard normal draws, grows as $\sqrt{2\ln L}$~\cite{david2003order}.
\begin{equation}
    \mathbb{E}[S_g]=\mu_g+\sigma_g\sqrt{1-\bar\rho_g}\;m_{L_g}
    \label{eq:size-advantage}
\end{equation}
Eqn.~\eqref{eq:size-advantage} separates relevance $\mu_g$ from a \textit{size advantage}, \ie, the part of the score a product draws from the number ($m_{L_g}$) and spread ($\sqrt{1-\bar\rho_g}$) of its records instead of its relevance. Thus, an equally relevant Head product can outrank a Tail product through $L_g$ alone, unless its images are near-duplicates ($\bar\rho_g\to1$). 
With one image per product, 17\% of the misidentified Tail queries are the fault of a Head product, compared to 85\% with all images indexed. 
%
%
In a global top-$k$, a look-alike also takes index records in proportion to its size (see supplementary), leaving $k^\star\leq k$ records of $g^\star$. 
Second, let $c$ of the $L_{g^\star}$ records of $g^\star$ state the answer. 
If, within $g^\star$, the image score of a record does not depend on whether it states the answer, the $k^\star$ records kept are a random draw with respect to the answer, and at least one of them states it with the hypergeometric probability in Eqn.~\eqref{eq:attribute-blind}.
%
\begin{equation}
    \Pr[\mathcal{R}_q^\star\cap\mathcal{C}_r\neq\emptyset]
    =
    1-\frac{\binom{L_{g^\star}-c}{k^\star}}{\binom{L_{g^\star}}{k^\star}}
    \label{eq:attribute-blind}
\end{equation}
For instance, at $k^\star=8$, for products with 20--49 images, image similarity keeps a record stating the answer among the 8 records of the right product (Answer Hit@8) for 0.71 of the questions, against 0.72 for a random draw, while ranking the same records by the question ($\rho$, Sec.~\ref{subsec:factorized-embeddings}) reaches 0.93. Since Eqn.~\eqref{eq:attribute-blind} falls as $k^\star$ falls, the size advantage also lowers evidence recall when $g^\star$ is identified. Thus, resisting \textbf{F1} requires that \textit{identification not decide} the whole context and that record selection depends on the attribute asked.

\vspace{-2mm}
\ifFtwo
\vspace{1mm}
\paragraph{F2: No off-the-shelf scorer is both precise and fair across products.} 
Cross-product questions ask for other products that share an attribute value $(f,v)$, \eg, every product with mint flavor. A scorer is \textit{fair} when every product holding $v$ is equally likely to be returned, which we measure by the 
\textit{Tail exposure} $e$, \ie, the recall on the Tail products with value $v$ divided by the recall on all products with $v$. 
%
Scoring each product by its best image or caption match inherits the size advantage of Eqn.~\eqref{eq:size-advantage}, and contrastive training that samples records rather than products gives Head products most of the training mass for every value~\cite{cui2021parametric}. 
For instance, on held-out indexed records, the most precise off-the-shelf scorer returns Tail products at about half their share (0.49), while the scorer that removes the size advantage loses precision (see supplementary). Thus, \textbf{\textit{the embedding that is precise within the corpus is not necessarily fair across products.}} 
Resisting \textbf{F2} therefore requires an attribute-specific space in which the same value aligns across products, with both training mass and retrieval scores balanced per product.
\fi

\vspace{1mm}
\paragraph{\Fgr: Representation completeness is not retrievability.}
HyperGraphRAG~\cite{luo2025hypergraphragretrievalaugmentedgenerationhypergraphstructured} preserves $n$-ary facts without pairwise decomposition
and retrieves them through two channels, \ie, an \textit{entity channel} that expands the retrieved entities to their incident facts, which the released implementation orders by degree before truncating them to the token budget, and a \textit{hyperedge channel} that matches facts to the query text and whose facts come first in the context.
Thus, a complete hypergraph does not guarantee that query-relevant facts are ranked early.

\textbf{Observation 1 (hub saturation).}
The entity channel ranks a fact $u$ reached from an entity $\nu$ by $\deg(\nu)+\deg(u)$, \ie, the number of facts of $\nu$ plus the number of entities of $u$, disregarding the query. If the $D$ facts of a retrieved hub $\nu$ outrank all other reached facts, they fill the first $D$ positions for every query, while only $n_{g,\nu}$ are about product $g$.

Thus, the query chooses the entities, but incidence counts order their facts. In our experiments, the hubs are generic, \eg, caption field names, and under one in 40 facts of the entity channel is about the pictured product (0.2--0.8 on average), 4--13$\times$ fewer than when the same candidate facts are ordered at random (see the supplementary). Importantly, \textbf{\textit{the degree order keeps fewer of the product's facts than ignoring the order altogether}}.
Thus, resisting \textbf{\Fgr} requires that hypergraph \textit{expansion} rank facts by query relevance rather than degree. 
Together, records\ifFtwo{}, other products,\fi{} and facts must be ranked by what the query asks rather than by how much a product is represented. \textbf{F1} needs no training, while \ifFtwo\textbf{F2} and \fi\textbf{\Fgr} require learned embeddings.

\subsection{\ours{}: Query-Aware Long-Tail Retrieval}
\label{subsec:factorized-embeddings}

\ours{} keeps the HG-Vis index, encoders, and generator, and changes only how evidence is scored, resisting each failure case of Sec.~\ref{subsec:method-failures} with one component (Fig.~\ref{fig:method}). \textbf{F1} needs no training, while \ifFtwo\textbf{F2} and \fi\textbf{\Fgr} learn lightweight projection heads. 
Let $\mathbf{x}$ and $\mathbf{t}$ denote off-the-shelf, $\ell_2$-normalized, image and text embeddings.

\paragraph{Query-aware evidence selection (\textbf{F1}).}
\ours{} meets both requirements of \textbf{F1} without training, with one change for each term of Sec.~\ref{subsec:method-failures}.
First, the context is allocated per product, \ie, the top $J$ products by $S_g$ enter the context, with the top-scoring product $\hat g$ receiving $k-(J-1)$ records and each runner-up a single record, such that a look-alike displaces at most one record of $\hat g$ whatever its size ($k^\star=k-J+1$ when $\hat g=g^\star$).
Second, the records of $\hat g$ are ranked by the question rather than the image, $\rho(q,r)=\langle\mathbf{t}_q,\bar{\mathbf{t}}_r\rangle$, where $\bar{\mathbf{t}}_r$ is the mean text embedding of $r$'s captions. Since the question names the attribute it asks and the captions state the answers, $\rho$ breaks the independence behind Eqn.~\eqref{eq:attribute-blind}, \ie, off-the-shelf text similarity already expresses what own-product questions ask.

\paragraph{Learned embeddings and supervision.}
Product identity stays in the image space. 
For each learned attribute type $f\in\mathcal{F}$ (\eg, flavor or strength), lightweight heads $h^{\mathrm{img}}_f$ and $h^{\mathrm{txt}}_f$ map into a $d_f$-dimensional space, and $\eta(\mathbf{a})=\mathbf{a}/\|\mathbf{a}\|_2$ normalizes outputs. A query uses its image, $\mathbf{q}^{f}=\eta(h^{\mathrm{img}}_f(\mathbf{x}_q))$; a record fuses its image and its $f$-caption, $\mathbf{z}^{f}(r)=\eta(h^{\mathrm{img}}_f(\mathbf{x}_r)+h^{\mathrm{txt}}_f(\mathbf{t}^{f}_r))$; and a fact uses its text, $\mathbf{z}^{f}(u)=\eta(h^{\mathrm{txt}}_f(\mathbf{t}_u))$. Each fact also receives an embedding $\boldsymbol{\zeta}(u)=\eta(h_{\zeta}(\mathbf{t}_u))$ in the image space, encoding the product it is about, and a selector $h_{\alpha}$ predicts weights $\boldsymbol{\alpha}(t_q)=\operatorname{softmax}(h_{\alpha}(\mathbf{t}_q))$ over $\mathcal{F}$. All losses share a temperature $\tau$. 
The heads never see query images or benchmark questions. A training anchor $r$ is an indexed image held out as if it were a query ($\mathbf{q}^{f}_r$ from $\mathbf{x}_r$ alone, its own captions and near-duplicates hidden), whose known product and attributes define positives and negatives; anchors are sampled product-uniformly.

\ifFtwo
\paragraph{Product-balanced cross-product matching (\textbf{F2}).}
We train the attribute heads on \textit{value sets}, where $\mathcal{H}_{f,v}\subseteq\mathcal{G}$ contains the products with value $v$ of attribute $f$. For an anchor record $r$ of product $g$, we sample products $\mathcal{S}_{f,v}\subseteq\mathcal{H}_{f,v}\setminus\{g\}$ uniformly and one record $r_{g'}$ of each, and define the \textit{value prototype} $\bar{\mathbf{z}}^{f}_{v}(g)=\eta(\sum_{g'\in\mathcal{S}_{f,v}}\mathbf{z}^{f}(r_{g'}))$. Thus, every product adds the same mass to a value, whatever its size. $\mathcal{L}_{\mathrm{pat}}$ (Eqn.~\eqref{eq:pattern-loss}) pulls the anchor's query $\mathbf{q}^{f}_r$ toward the prototypes of the values $\mathcal{V}^{f}_r$ that $r$'s captions state, against those of other values of $f$ sampled at random, which together form $\mathcal{V}^{f}$.
\begin{equation}
    \mathcal{L}_{\mathrm{pat}}
    =
    -\log
    \frac{\sum_{v\in\mathcal{V}^{f}_r}
        \exp(\langle\mathbf{q}^{f}_r,\bar{\mathbf{z}}^{f}_{v}(g)\rangle/\tau)}
         {\sum_{v'\in\mathcal{V}^{f}}
        \exp(\langle\mathbf{q}^{f}_r,\bar{\mathbf{z}}^{f}_{v'}(g)\rangle/\tau)}
    \label{eq:pattern-loss}
\end{equation}
At retrieval, a cross-product question identifies $\hat g$ by $S_g$ as in \textbf{F1}, and the records of $\hat g$ most similar to the query image enter the context first, giving the generator $\hat g$'s value. 
Since values such as strength are rarely visible, the \textit{cross-product query} $\mathbf{p}^{f}=\eta(\mathbf{q}^{f}+\mathbf{c}^{f}(\hat g)+w_{\mathrm{d}}\,\mathbf{e}^{f})$ adds the normalized mean $\mathbf{c}^{f}(\hat g)$ of $\mathbf{z}^{f}$ over $\hat g$'s records that state $f$, and $\mathbf{e}^{f}=\eta(h^{\mathrm{txt}}_f(\mathbf{t}_{\mathrm{d}}))$, the embedding of the image description $t_{\mathrm{d}}$ (Sec.~\ref{subsec:hg-ladder}) in the space of $f$. 
A record of another product (\ie, $g \neq \hat{g}$) scores $a(r)=\sum_f\alpha_f(t_q)\langle\mathbf{p}^f,\mathbf{z}^f(r)\rangle$, with the selector weights $\boldsymbol{\alpha}$ of \textbf{\Fgr} (Eqn.~\eqref{eq:fact-key}), and the score $\bar{a}_g$ of product $g$ is the log-mean-exp (LME) of its record scores as in Eqn.~\ref{eq:count-norm}, which moves from the best record's score ($\tau_{\mathrm{set}}\to0$), with the size advantage of Eqn.~\eqref{eq:size-advantage}, to the mean ($\tau_{\mathrm{set}}\to\infty$), which averages away the value, while the division by $L_g$ offsets the growth of $m_{L_g}$ (see the supplementary). 
\begin{equation}
    \bar a_g
    =
    \tau_{\mathrm{set}}\log\frac{1}{L_g}\sum_{r\in\mathcal{R}_g}\exp\big(a(r)/\tau_{\mathrm{set}}\big),
    \label{eq:count-norm}
\end{equation}
Thus, \textbf{\textit{$\mathcal{L}_{\mathrm{pat}}$ balances the training mass and LME the retrieval scores per product}}, as \textbf{F2} requires. 
\fi

\paragraph{Query-aware fact ranking (\textbf{\Fgr}).}
For \textbf{\Fgr}, \ours{} keeps the hyperedge channel, whose similarity already matches the question and the image description, and replaces the degree key of the entity channel~\cite{luo2025hypergraphragretrievalaugmentedgenerationhypergraphstructured} with the learned key in Eqn.~\eqref{eq:fact-key}.
\begin{equation}
    \kappa(q,u)
    =
    \left\langle\mathbf{x}_q,\boldsymbol{\zeta}(u)\right\rangle
    +
    \sum_{f\in\mathcal{F}}\alpha_f(t_q)
    \left\langle\mathbf{q}^{f},\mathbf{z}^{f}(u)\right\rangle
    \label{eq:fact-key}
\end{equation}
The first term $\left\langle\mathbf{x}_q,\boldsymbol{\zeta}(u)\right\rangle$ answers \textit{which product} the fact is about, and the second answers \textit{whether it states the asked attribute}, which degree ignores. Unlike the degree key of Observation~1, $\kappa$ depends on the query, and a fact's rank is no longer subject to incidence. 
\ifFtwo{} For cross-product questions, the identity term is dropped and $\mathbf{q}^{f}$ is replaced by $\mathbf{p}^{f}$.\fi{}
We train $\kappa$ on the very facts HyperGraphRAG reaches, \ie, for an anchor $r$ of product $g$ and attribute $f$, the candidates $\mathcal{N}(g)\subseteq\mathcal{E}$ are the facts incident to the entities extracted from $g$'s records and pages, \ie, the facts the entity channel ranks when $g$ is identified. Positives $\mathcal{U}^{+}_{r,f}$ are facts about $g$ that state $r$'s value of $f$, and 
negatives $\mathcal{U}^{-}_{r,f}$ are of two kinds, \ie, (i) other products' facts sampled in proportion to their degree key, and (ii) silent on stating $f$ (refer to the supplementary). 
Since the queried attribute is known during training, $\boldsymbol{\alpha}$ is replaced by its indicator, $\kappa_f(r,u)=\langle\mathbf{x}_r,\boldsymbol{\zeta}(u)\rangle+\langle\mathbf{q}^{f}_r,\mathbf{z}^{f}(u)\rangle$, and Eqn.~\eqref{eq:fact-loss} assigns greater probability mass to the positives.
\begin{equation}
    \mathcal{L}_{\mathrm{fact}}
    =
    -\log
    \frac{\sum_{u\in\mathcal{U}^{+}_{r,f}}
        \exp(\kappa_f(r,u)/\tau)}
         {\sum_{u'\in\mathcal{U}^{+}_{r,f}\cup\mathcal{U}^{-}_{r,f}}
        \exp(\kappa_f(r,u')/\tau)}
    \label{eq:fact-loss}
\end{equation}

\paragraph{Full objective.}
The queried attribute is unknown at query time, and the selector $h_{\alpha}$ is trained alone with $\mathcal{L}_{\alpha}=-\log\alpha_{f(t)}(t)$ over 42 template questions $t$ labeled with their attribute type $f(t)$; the other losses use each anchor's known attribute. 
With loss weights $\lambda$, the complete objective is $\mathcal{L}=\ifFtwo\lambda_{\mathrm{pat}}\mathcal{L}_{\mathrm{pat}}+\fi\lambda_{\mathrm{fact}}\mathcal{L}_{\mathrm{fact}}+\lambda_{\alpha}\mathcal{L}_{\alpha}$, where\ifFtwo{} $\mathcal{L}_{\mathrm{pat}}$ resists \textbf{F2} and\fi{} $\mathcal{L}_{\mathrm{fact}}$ resists \textbf{\Fgr}, while \textbf{F1} needs no training. 
%
%
Only heads are trained ($h^{\mathrm{img}}_f$ and $h^{\mathrm{txt}}_f$ for each $f\in\mathcal{F}$, $h_{\zeta}$, and $h_{\alpha}$); 
the encoders, index, and generator are unchanged.
\section{Experimental Results}
\label{sec:experiments}

\subsection{Experimental Setup}
\label{subsec:implementation}

\paragraph{Evaluation setup.}
We report all results on the test split of the long-tail tiers (Sec.~\ref{sec:dataset}), with a knowledge base of images, their attribute captions, and the passages (configuration \textbf{C}, other configurations in the supplementary). Of the 204 cross-product test questions, 69 list candidate brands that every method restates, and we score the remaining 135 \textit{open} questions.

\paragraph{Baselines.}
We compare \textit{document RAG}, \ie, no retrieval, standard chunk RAG, HippoRAG~2~\cite{gutiérrez2025ragmemorynonparametriccontinual}, and HyperGraphRAG~\cite{luo2025hypergraphragretrievalaugmentedgenerationhypergraphstructured} (HG-Doc), and \textit{multimodal RAG}, \ie, no retrieval with the query image, standard multimodal (MM) RAG, MuRAG~\cite{chen2022muragmultimodalretrievalaugmentedgenerator}, Wiki-LLaVA~\cite{caffagni2024wikillava}, RAG-Anything~\cite{guo2025raganythingallinoneragframework}, and our HyperGraphRAG extensions HG-Cap and HG-Vis (Sec.~\ref{subsec:hg-ladder}). All methods share the retrieval budget (eight product records and eight passages) and input prompts.

\paragraph{Models and hyperparameters.}
The off-the-shelf encoders are SigLIP-L/16~\cite{zhai2023siglip} for images and bge-m3~\cite{chen2024bgem3} for text, and the generators are GPT-5.4-nano and Qwen3-VL-8B~\cite{bai2025qwen3vl}. \ours{} trains only the attribute, fact, and selector heads (Sec.~\ref{subsec:factorized-embeddings}), with $\mathcal{F}=\{$\texttt{flavor}, \texttt{strength}, \texttt{claim}, \texttt{imagery}, \texttt{palette}$\}$ and $d_f=256$. Own-product contexts share $k=8$ records between $J=2$ products, value prototypes span $J_{\mathrm{pat}}=8$ products, and cross-product retrieval uses $\tau_{\mathrm{set}}=0.007$ and $w_{\mathrm{d}}=0.5$, all chosen on the development split. 
Further details (additional encoders) are in the supplementary.

\paragraph{Metrics.}
Keyword overlap (F1 score) naively rewards responses that simply list every value. Thus, we score each response against diverse answer specifications, and separate evidence retrieval and utilization. 
\textit{Accuracy} (\mAcc) is the fraction of questions whose response states every gold value (a question may ask for several, \eg, a flavor and a strength) and no wrong value, regardless of $\mathcal{C}$.
For own-product questions,
\textit{evidence recall} (\mEvR) is the fraction of gold values stated by at least one record in $\mathcal{C}_r$.
We call a question \textit{supported} when $\mathcal{C}_r$ states all of its gold values.
\textit{Grounded accuracy} (\mGAcc) is the fraction of questions that are supported and answered correctly,
and \textit{evidence use} (\mEvU) is the accuracy on supported questions. 
On head-choose questions, \textit{intrusion} (\mIntr) is the share of retrieved records held by the look-alike with the wrong option, for Head (\mIntrH) and matched Tail (\mIntrT) look-alikes.
For cross-product questions, \textit{set recall} (\mSetR) is the fraction of answer products named in the response, \textit{set precision} (\mSetP) the fraction of named products that are answer products, and \textit{grounded set recall} (\mGSetR) the fraction of answer products named with a record stating their value in $\mathcal{C}_r$.
All metrics lie in $[0,1]$, and higher is better, except \mIntr{} (lower is better) and the gap \mIntrH$-$\mIntrT{} in $[-1,1]$. 
All metrics are micro averages with 95\% bootstrap intervals clustered by product, paired over questions for cross-product differences. 
In all tables, $^{*}$ marks a difference whose 95\% interval excludes zero, \ie, from document Standard RAG with the same generator in Table~\ref{tab:main}, from the row above in Table~\ref{tab:ablations}, and from HG-Cap (\mGSetR{}) or from zero (\mIntrH$-$\mIntrT{}) in Table~\ref{tab:longtail}.

\subsection{Multimodal Retrieval and Generation}
\label{subsec:multimodal-generation}

\begin{table*}[t]
\centering
\footnotesize
\setlength{\tabcolsep}{4pt}
\caption{
    Performance on the \bench{} own-product queries (test split). 
    Note: \mEvR{} and \mIntr{} depend only on retrieval, and Q-img and Ctx-img mark whether the generator receives the query image and the retrieved images. $^{\dagger}$Training-free variant, $^{\ddagger}$our HyperGraphRAG extensions, and \textbf{bold} = best.
}
\vspace{-3mm}
\label{tab:main}
\resizebox{\textwidth}{!}{
\begin{tabular}{llcccccccccccc}
\toprule
& & & & & & \multicolumn{4}{c}{\textbf{GPT-5.4-nano}} & \multicolumn{4}{c}{\textbf{Qwen3-VL-8B}} \\
\cmidrule(lr){7-10} \cmidrule(lr){11-14}
\textbf{Method} & \textbf{Structure} & \textbf{Q-img} & \textbf{Ctx-img} & \textbf{\mEvR} & \textbf{\mIntr}$\downarrow$ & \textbf{\mAcc$_{\mathrm{Mid}}$} & \textbf{\mAcc$_{\mathrm{Tail}}$} & \textbf{\mGAcc} & \textbf{\mEvU} & \textbf{\mAcc$_{\mathrm{Mid}}$} & \textbf{\mAcc$_{\mathrm{Tail}}$} & \textbf{\mGAcc} & \textbf{\mEvU} \\
\midrule
\multicolumn{14}{l}{\textit{Document RAG}} \\
No retrieval & -- & \xmark & \xmark & -- & -- & 0.347$^{*}$ & 0.230$^{*}$ & 0.000$^{*}$ & -- & 0.459 & 0.289$^{*}$ & 0.000$^{*}$ & -- \\
Standard RAG & chunks & \xmark & \xmark & 0.753 & 0.064 & 0.694 & 0.640 & 0.581 & 0.811 & 0.347 & 0.394 & 0.359 & 0.501 \\
HippoRAG~2~\cite{gutiérrez2025ragmemorynonparametriccontinual} & pairwise graph & \xmark & \xmark & 0.753 & 0.064 & 0.704 & 0.638 & 0.586 & \textbf{0.818} & 0.306 & 0.355$^{*}$ & 0.329$^{*}$ & 0.459 \\
HG-Doc (HyperGraphRAG~\cite{luo2025hypergraphragretrievalaugmentedgenerationhypergraphstructured}) & fixed hypergraph & \xmark & \xmark & 0.753 & 0.064 & 0.643 & 0.640 & 0.567 & 0.791 & 0.347 & 0.420 & 0.382 & 0.533 \\
\midrule
\multicolumn{14}{l}{\textit{Multimodal RAG}} \\
No retrieval & -- & \cmark & \xmark & -- & -- & 0.469$^{*}$ & 0.271$^{*}$ & 0.000$^{*}$ & -- & 0.316 & 0.126$^{*}$ & 0.000$^{*}$ & -- \\
Standard MM-RAG & chunks & \cmark & \cmark & 0.753 & 0.064 & 0.653 & 0.640 & 0.575 & 0.803 & 0.500$^{*}$ & 0.526$^{*}$ & 0.488$^{*}$ & 0.681$^{*}$ \\
MuRAG$^{\dagger}$~\cite{chen2022muragmultimodalretrievalaugmentedgenerator} & joint memory & \cmark & \cmark & 0.696 & 0.088 & 0.684 & 0.576$^{*}$ & 0.522$^{*}$ & 0.806$^{*}$ & 0.490$^{*}$ & 0.489$^{*}$ & 0.455$^{*}$ & \textbf{0.702}$^{*}$ \\
Wiki-LLaVA$^{\dagger}$~\cite{caffagni2024wikillava} & hierarchical & \cmark & \cmark & 0.813 & 0.107 & 0.582 & 0.688$^{*}$ & 0.629$^{*}$ & 0.804 & 0.439 & 0.507$^{*}$ & 0.477$^{*}$ & 0.610$^{*}$ \\
RAG-Anything~\cite{guo2025raganythingallinoneragframework} & multimodal graph & \cmark & \cmark & 0.753 & 0.064 & 0.673 & 0.654 & 0.572 & 0.798 & 0.459$^{*}$ & 0.551$^{*}$ & 0.481$^{*}$ & 0.671$^{*}$ \\
HG-Cap$^{\ddagger}$ & hypergraph + image text & \cmark & \cmark & 0.407 & \textbf{0.023} & 0.367$^{*}$ & 0.382$^{*}$ & 0.267$^{*}$ & 0.699$^{*}$ & 0.439 & 0.283$^{*}$ & 0.228$^{*}$ & 0.612$^{*}$ \\
HG-Vis$^{\ddagger}$ & hypergraph + visual channel & \cmark & \cmark & 0.806 & 0.080 & 0.684 & 0.707$^{*}$ & 0.624$^{*}$ & 0.806 & 0.490 & 0.587$^{*}$ & 0.517$^{*}$ & 0.667$^{*}$ \\
\midrule
\ours{} (Ours) & HG-Vis + learned embeddings & \cmark & \cmark & \textbf{0.923} & 0.081 & \textbf{0.857}$^{*}$ & \textbf{0.749}$^{*}$ & \textbf{0.740}$^{*}$ & 0.817 & \textbf{0.704}$^{*}$ & \textbf{0.618}$^{*}$ & \textbf{0.610}$^{*}$ & 0.673$^{*}$ \\
\bottomrule
\end{tabular}}
\end{table*}

Table~\ref{tab:main} compares structures and generator inputs on own-product queries. First, structure alone does not help document RAG, since HippoRAG~2 and HG-Doc retrieve the same records as standard RAG (\mEvR{} 0.753) and reach a similar \mGAcc{} (0.586 and 0.567 vs.\ 0.581 with GPT-5.4-nano). 
Second, among multimodal methods, structure helps considerably only when it keeps more data---images (\mEvR{} 0.407 for HG-Cap vs.\ 0.806 for HG-Vis). 
Lastly, \ours{} raises \mEvR{} to 0.923 and \mGAcc{} over HG-Vis with both generators (0.740 vs.\ 0.624 with GPT-5.4-nano, 0.610 vs.\ 0.517 with Qwen3-VL-8B), while \mEvU{} barely changes (0.817 vs.\ 0.806). Thus, \textbf{\textit{the gain comes from evidence retrieval rather than using the evidence}}.

\begin{figure}[!t]
\centering
\includegraphics[width=0.85\columnwidth]{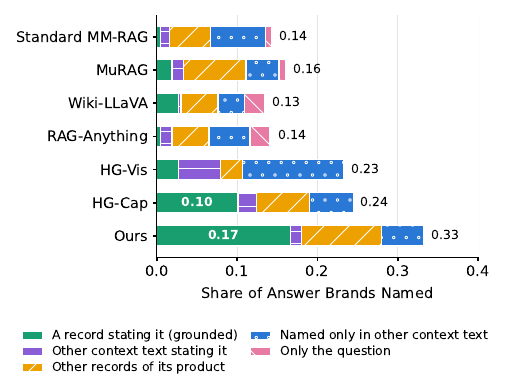}
\caption{
    Sources of the answer brands named by each multimodal RAG method on open cross-product questions (test split, GPT-5.4-nano). \textbf{Best viewed in color and with zoom.}
}
\label{fig:evidence-use}
\vspace{-3mm}
\end{figure}

\subsection{Ablation Studies}
\label{subsec:hypergraph-ablations}

\begin{table}[t]
\centering
\footnotesize
\setlength{\tabcolsep}{4pt}
\caption{
    Ablations on HG-Vis (test split, configuration \textbf{C}, GPT-5.4-nano) for (a) own-product and (b) open cross-product questions. FactHit is the fraction of questions with a fact of the pictured product stating the answer in the context. Without \textbf{\Fgr}, facts are ranked by degree, and \textbf{F2} includes LME pooling and the graph-reached products. 
}
\label{tab:ablations}
\resizebox{\columnwidth}{!}{
\begin{tabular}{lccccc}
\toprule
\multicolumn{6}{l}{\textit{(a) Own-product questions}} \\
& \textbf{F1} & \textbf{\Fgr} & \textbf{\mEvR}$\uparrow$ & \textbf{FactHit}$\uparrow$ & \textbf{\mGAcc}$\uparrow$ \\
\midrule
HG-Vis &  &  & 0.806 & 0.657 & 0.624 \\
 & \cmark &  & \textbf{0.923} & 0.657 & 0.728$^{*}$ \\
\midrule
\ours{} & \cmark & \cmark & \textbf{0.923} & \textbf{0.688} & \textbf{0.740} \\
\ifFtwo
\midrule\midrule
\multicolumn{6}{l}{\textit{(b) Cross-product questions}} \\
& \textbf{F2} & \textbf{\Fgr} & \textbf{CandR$_{\mathrm{Tail}}$}$\uparrow$ & \textbf{Hit@40}$\uparrow$ & \textbf{\mGSetR}$\uparrow$ \\
\midrule
HG-Vis &  &  & 0.021 & 0.035 & 0.027 \\
 & \cmark &  & 0.126 & 0.035 & 0.138$^{*}$ \\
\midrule
\ours{} & \cmark & \cmark & \textbf{0.195} & \textbf{0.983} & \textbf{0.166} \\
\fi
\bottomrule
\end{tabular}}
\end{table}

Table~\ref{tab:ablations} adds each component to HG-Vis. First, the training-free \textbf{F1} raises \mEvR{} from 0.806 to 0.923 and \mGAcc{} from 0.624 to 0.728.
\ifFtwo{} Second, \textbf{F2} raises the fraction of Tail answer products in the context (CandR$_{\mathrm{Tail}}$) from 0.021 to 0.126 and \mGSetR{} from 0.027 to 0.138.\fi{} 
Lastly, the fact key of \textbf{\Fgr} raises the fact answer Hit@40, \ie, the share of held-out records with a fact of their product stating the answer among the top 40 facts that enter $\mathcal{C}_t$, from 0.035 to 0.983. 
Thus, \textbf{\textit{the entity channel now almost always keeps the product's fact stating the answer, where degree almost never did}}. 
On \bench{}'s test questions, \textbf{\Fgr} raises FactHit from 0.657 to 0.688 on own-product questions\ifFtwo{} and CandR$_{\mathrm{Tail}}$ from 0.126 to 0.195 on cross-product questions, since the graph-reached products come from the facts it keeps\fi{}. 
The answer performance gains are small and not significant (\mGAcc{} $+0.012$\ifFtwo{}, \mGSetR{} $+0.028$\fi{}), since \mGAcc{}\ifFtwo{} and \mGSetR{}\fi{} credit records rather than facts, and \textbf{F1} already retrieves a supporting record for 92\% of the gold values of own-product questions. Together, these results demonstrate that each component counters the failure case it targets, with \textbf{F1}\ifFtwo{} and \textbf{F2}\fi{} carrying most of the answer gains. Further ablations are in the supplementary.

\subsection{Where Do Gains Come From?}
\label{subsec:long-tail-vqa-exp}

\begin{table}[t]
\centering
\footnotesize
\setlength{\tabcolsep}{3pt}
\caption{
    Results by question family on \bench{} (test split, configuration \textbf{C}, GPT-5.4-nano). Best viewed with zoom.
}
\label{tab:longtail}
\vspace{-2mm}
\setlength{\tabcolsep}{2pt}
\resizebox{\columnwidth}{!}{
\begin{tabular}{lcccccccc}
\toprule
& \multicolumn{5}{c}{\textbf{Own-product}} & \multicolumn{3}{c}{\textbf{Cross-product}} \\
\cmidrule(lr){2-6} \cmidrule(lr){7-9}
\textbf{Method} & \textbf{Hidden-one} & \textbf{Hidden-all} & \textbf{Two-hop} & \textbf{Head-choose} & \textbf{\mIntrH$-$\mIntrT} & \textbf{\mSetR} & \textbf{\mSetP} & \textbf{\mGSetR} \\
\midrule
Standard MM-RAG & 0.691 & 0.408 & 0.466 & 0.718 & +0.012 & 0.102 & 0.147 & 0.005$^{*}$ \\
MuRAG$^{\dagger}$ & 0.586 & 0.167 & 0.425 & 0.709 & +0.072$^{*}$ & 0.115 & 0.154 & 0.019$^{*}$ \\
Wiki-LLaVA$^{\dagger}$ & 0.737 & 0.417 & 0.521 & 0.742 & +0.065$^{*}$ & 0.116 & 0.172 & 0.027$^{*}$ \\
RAG-Anything & 0.678 & 0.392 & 0.507 & 0.738 & +0.012 & 0.099 & 0.143 & 0.005$^{*}$ \\
HG-Cap$^{\ddagger}$ & 0.250 & 0.058 & 0.247 & 0.515 & +0.001 & 0.197 & 0.218 & 0.101 \\
HG-Vis$^{\ddagger}$ & \textbf{0.757} & 0.450 & 0.521 & 0.775 & +0.041$^{*}$ & 0.188 & 0.183 & 0.027$^{*}$ \\
\midrule
\ours{} (Ours) & \textbf{0.757} & \textbf{0.475} & \textbf{0.575} & \textbf{0.859} & +0.029 & \textbf{0.295} & \textbf{0.279} & \textbf{0.166}$^{*}$ \\
\bottomrule
\end{tabular}}
\vspace{-4mm}
\end{table}

Table~\ref{tab:longtail} breaks the gains down by question family. On own-product questions, \ours{} gains most on the families that need another record of the pictured product, \ie, head-choose (0.859 vs.\ 0.775 for HG-Vis), two-hop, and hidden-all, and its Head look-alikes no longer intrude significantly more than matched Tail ones, since a look-alike displaces at most one record. On cross-product questions, \ours{} reaches the highest \mSetR{} (0.295), \mSetP{} (0.279), and \mGSetR{} (0.166 vs.\ 0.101 for HG-Cap). Thus, \ours{} \textbf{\textit{consistently retrieves the right evidence both within the pictured product and across products}}.

\label{subsec:evidence-use} 

Since \mSetR{} credits any named brand, we trace each named answer brand to its source in the prompt (Fig.~\ref{fig:evidence-use}). No method names a correct brand absent from its prompt, \ie, methods differ in their evidence rather than in what the generator knows. HG-Vis names as many answer brands as HG-Cap (0.23 vs.\ 0.24) but grounds far fewer (0.03 vs.\ 0.10), since most of its brands appear only in $\mathcal{C}_t$ without a fact stating the value. \ours{} names 0.33 and grounds 0.17 of the answer brands, $+0.07$ over HG-Cap (95\% CI $[+0.02,+0.11]$), mostly on Tail queries.
\section{Conclusion}
\label{sec:conclusion}

In this work, we studied weak-key retrieval for public health surveillance, where an image identifies a sparsely represented product but the answer is stated elsewhere. 
Off-the-shelf multimodal RAG favors well-represented products, as nearest-image retrieval rewards image count and more often ignores queried attributes,
\ifFtwo{} precise cross-product matching \textit{under}-returns Tail products,\fi{} and degree-ranked expansion prefers generic hub entities. 
Since these failure cases lie in how evidence is scored, \ours{} learns only these scores, from the index alone. 
Together, its components decide which product a query depicts, which evidence answers it, and which facts the graph contributes, raising grounded accuracy and grounded set recall over every baseline. 

\paragraph{Limitations and scope.}
\dataset{} covers a single domain. 
Our metrics match responses against answer specifications rather than judging them, and grounding means that a supporting record reached the context, not that the generator relied on it. 
Cross-product retrieval remains hard; set recall stays low for all methods, scoring only questions that list no candidate answers. 
Lastly, the cross-product settings were chosen on the smaller development split.

\section*{LLM Usage Statement}
We used ChatGPT and Claude to assist with language editing Claude to assist with code development. The authors reviewed and verified the resulting text and code, and take full responsibility for the submission's accuracy, originality, citations, and reproducibility.
{
    \small
    \bibliographystyle{ieeenat_fullname}
    \bibliography{main}
}


\end{document}